\pdfoutput=1
\documentclass[conference]{IEEEtran}
\usepackage{times}

\usepackage[numbers]{natbib}

\usepackage{amsmath,amssymb,booktabs,graphicx}
\usepackage[bookmarks=true,hidelinks]{hyperref}
\hypersetup{
  pdftitle={Internalizing Sensorimotor Foresight Without Goal Images: Brain-Inspired Goal-Free Predictive JEPA Approaches Calibrated Visual Subgoal Ceilings},
  pdfauthor={Tim Yu, Lin Xuhan, Senhua Zhu, Siyuan Nong, Pengcheng Yu}
}

\title{Internalizing Sensorimotor Foresight Without Goal Images:\\Brain-Inspired Goal-Free Predictive JEPA Approaches Calibrated Visual Subgoal Ceilings}
\author{\IEEEauthorblockN{Tim Yu\quad Lin Xuhan\quad Senhua Zhu\quad Siyuan Nong\quad Pengcheng Yu}
\IEEEauthorblockA{Lab for Brain-Inspired Embodied Intelligence, EBKernel Technologies Co., Ltd.\\
{\footnotesize\texttt{tim@ebkernel.com},\ \texttt{Linxuhan27@gmail.com},\ \texttt{zhusenhua@ebkernel.com},\ \texttt{nongsiyuan@ebkernel.com},\ \texttt{jack@ebkernel.com}}}}
\date{}

\begin{document}
\maketitle
\pagestyle{plain}\thispagestyle{plain}

\begin{abstract}
\setlength{\emergencystretch}{3em}
Explicit visual subgoal conditioning strengthens multi-stage vision-language-action (VLA) manipulation over global language alone, yet retrieving or generating reference goal images at deployment adds latency, introduces stage-switch encoding spikes, and degrades when demonstration layouts become stale. Biological sensorimotor control points to a complementary brain-inspired principle: rather than matching live observations against external goal photographs during execution, the brain pairs top-down prefrontal stage framing with internalized predictive coding---shaping prospective latent representations during learning so skilled action proceeds without online sensory goal templates. We investigate how closely such \emph{goal-free internalized foresight}---using zero goal images or visual lookup tables at inference---can push a $\pi_{0.5}$ manipulation policy toward visual-subgoal ceilings across 24 simulated RoboMemArena tasks (seed 42, unified paired evaluation). Starting from vanilla $\pi_{0.5}$ conditioned only on global instructions (\textsc{Pure}, 18.75\% terminal success on the matched 480-case same-device subset and 19.25\% / 32.25\% stage completion in the historical 24-task baseline, with 0\% on 10 long-horizon tasks), zero-parameter top-down stage prompt structuring (\textsc{Stage-Text}, prepending an independently tokenized \texttt{Subtask:} span with a single BOS) first lifts goal-free execution to 34.12\% (60.38\% stage completion, $N=2,400$). Keeping the PaliGemma prefix strictly goal-free ($B=[V,T]$, 968 slots), we append 16 block-causal prospective queries ($B\to F\to A$, \textsc{Foresight-JEPA}) supervised solely during training to forecast offline $t{+}10$ frozen V-JEPA~2-AC spatiotemporal latents via a 38-leaf decoder discarded at deployment. Across all 2,400 matched starts with zero dropped episodes, goal-free \textsc{Foresight-JEPA} reaches \textbf{39.29\%} terminal success (63.96\% stage completion), outperforming \textsc{Stage-Text} by \textbf{$+5.17$ percentage points (pp)} ($[+3.25, +7.08]$, 17/2/5 tasks; $+7.71$ pp $[+5.21, +10.21]$ on 1,440 strict same-device starts) and static-appearance foresight (\textsc{Foresight-SigLIP}, 34.96\%) by \textbf{$+4.33$ pp} ($[+2.46, +6.17]$), while running at \textbf{54.44\,ms} (18.37\,Hz) with zero steady-state query overhead. Auditing four oracle-goal controls (\textsc{RGB}, \textsc{RGB-L2}, \textsc{Pooled}, \textsc{Full}) across 2,400 same-device starts further exposes a cross-modal gain-control confound: an apparent $+10.62$ pp gap between visible-goal reconstruction (\textsc{Full}, 42.88\%) and unnormalized \textsc{RGB} (32.25\%) is overwhelmingly a $\approx 190\times$ token-norm artifact ($197.92$ vs.\ $1.06$), as per-token $\ell_2$ divisive normalization alone (\textsc{RGB-L2}) captures $+9.58$ pp ($[+7.71, +11.46]$) to reach 41.83\%, whereas $4\times$ pooling (42.04\%) and visible-goal autoencoding ($+1.04$ pp $[-0.96, +2.96]$) add no reliable terminal gain. Against this calibrated \textsc{RGB-L2} ceiling, goal-free \textsc{Foresight-JEPA} retains \textbf{93.9\%} of terminal success ($-2.54$ pp overall; $-2.15$ pp $[-4.59, +0.28]$ on 1,679 strict same-device cases), matches stage completion within statistical noise ($-0.93$ pp), cuts steady-state replan latency by 10.9\%, and eliminates the 73.57\,ms stage-change encoding spike.
\end{abstract}

\section{Introduction}
Long-horizon robotic manipulation policies conditioned solely on global task instructions often collapse across multi-stage dependencies: on the 24 RoboMemArena tasks~\cite{lei2026robomemarena}, vanilla $\pi_{0.5}$ (\textsc{Pure}) achieves only 18.75\% terminal success on our matched 480-case paired subset (19.25\% TSR / 32.25\% stage completion across 2,400 historical starts) and 0\% on 10 multi-stage drawer, pouring, and microwave tasks. Under partial observability, identical visual scenes demand different actions at different task phases. Given high-level stage instructions, a zero-parameter intervention---prepending the active stage description via structured dual SentencePiece tokenization (\textsc{Stage-Text})---substantially raises language-only execution, yet a wide gap still separates stage-text conditioning from explicit visual subgoals~\cite{nair2018rig,octo2024,black2023susie,physicalintelligence2026pi07}. Supplying visual subgoals at rollout, however, couples low-level control to external image retrieval or diffusion pipelines that add latency, trigger stage-boundary encoding spikes, and degrade when object layouts shift in a new scene.

Human sensorimotor control suggests an alternative computational principle. Skilled sequential manipulation does not rely on consulting external reference photographs online; instead, cognitive and motor neuroscience highlight the synergy of \emph{top-down prefrontal task-set framing}, which maintains active stage context to resolve perceptual aliasing across phases~\cite{miller2001integrative,wilson2014orbitofrontal}, and \emph{internalized predictive coding} (forward internal models), whereby sensorimotor circuits learn during practice to forecast action-conditioned state transitions so prospective latent states guide rapid execution without explicit sensory reconstruction~\cite{rao1999predictive,wolpert1998internal,friston2010free,stachenfeld2017hippocampus}. Moreover, the visual two-streams hypothesis predicts that closed-loop action depends on anticipating \emph{dorsal spatiotemporal dynamics} rather than \emph{ventral static appearance}~\cite{goodale1992separate}.

\begin{figure*}[t]
\centering
\includegraphics[width=\linewidth]{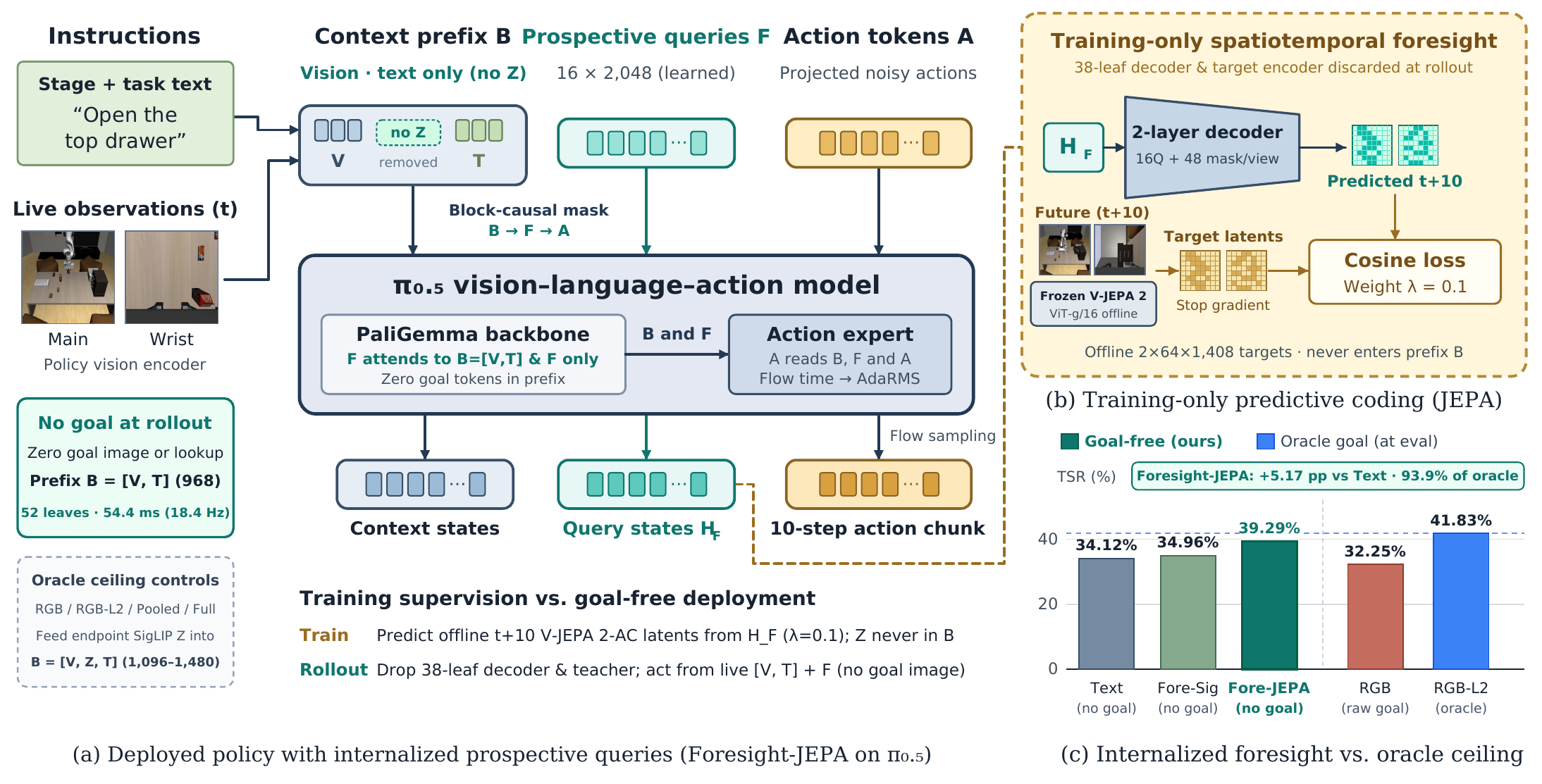}
\caption{Brain-inspired internalized foresight architecture and headline paired evaluation of Goal-Free Predictive JEPA (\textsc{Foresight-JEPA}) on $\pi_{0.5}$. \textbf{(a)} Compiled goal-free deployment graph: live dual-camera observations ($V$) and top-down stage+task framing ($T$) form a strictly goal-free context prefix $B=[V,T]$ (968 slots; external goal $Z$ removed). Sixteen learnable prospective queries $F\in\mathbb{R}^{16\times 2048}$ attend strictly to $B$ and $F$ inside the PaliGemma backbone under block-causal mask $B\to F\to A$, and the flow-matching action expert (modulated via AdaRMS) reads $[B,F,A]$ to sample a 10-step action chunk at 54.44\,ms (18.37\,Hz). \textbf{(b)} Training-only predictive coding branch (discarded at rollout): a 2-layer 38-leaf decoder maps query states $H_F$ (plus 48 mask tokens per view) to forecast offline $t{+}10$ frozen V-JEPA~2-AC ViT-g/16 spatiotemporal latents ($2\times 64\times 1{,}408$) under stop-gradient cosine loss ($\lambda=0.1$); target latents never enter prefix $B$. \textbf{(c)} Paired terminal success across 24 RoboMemArena tasks (2,400 starts, seed 42): spatiotemporal foresight (\textsc{Foresight-JEPA}) gains $+5.17$\,pp over \textsc{Stage-Text} ($+4.33$\,pp over static-appearance \textsc{Foresight-SigLIP}) and retains 93.9\% of the divisive-normalized oracle ceiling (\textsc{RGB-L2}).}
\label{fig:arch}
\end{figure*}

Motivated by this brain-inspired cognitive world model view---at the level of functional computation rather than spiking circuitry---and by Joint-Embedding Predictive Architectures (JEPA)~\cite{assran2023ijepa,assran2025vjepa2,sun2026vlajepa,liu2026stagewam}, we ask whether a VLA policy can internalize visual-subgoal benefits during training \emph{with zero goal images or lookup tables at inference}. Building on \textsc{Stage-Text} on $\pi_{0.5}$~\cite{physicalintelligence2025pi05} (Fig.~\ref{fig:arch}), we keep the PaliGemma prefix strictly goal-free ($B=[V,T]$) and append 16 prospective queries $F$ under a block-causal mask $B\to F\to A$ (\textsc{Foresight-JEPA}), supervised only during training to predict offline $t{+}10$ frozen V-JEPA~2-AC~\cite{assran2025vjepa2} spatiotemporal latents. At rollout, both the 38-leaf decoder and V-JEPA~2 teacher are compiled away, adding only 32,768 parameters (52 vs.\ 51 leaves) and zero latency overhead.

Judging how closely internalized foresight approaches visual-subgoal ceilings requires an unconfounded oracle benchmark that disentangles cross-modal feature scale, query capacity, and inference-time goal visibility. Pairing our four-arm goal-free ladder (\textsc{Pure}, \textsc{Stage-Text}, \textsc{Foresight-SigLIP}, \textsc{Foresight-JEPA}) with a single-variable oracle suite (\textsc{RGB}, \textsc{RGB-L2}, \textsc{Pooled}, \textsc{Full}) on identical 24-task RoboMemArena data~\cite{lei2026robomemarena} (seed 42, 30,000 updates, unified paired protocol) yields three main findings:
\begin{itemize}
  \item \textbf{Internalized spatiotemporal foresight closes most of the visual-subgoal gap without inference goals, selectively favoring dynamics over static appearance.} With zero goal tokens in the prefix, \textsc{Foresight-JEPA} improves terminal success over \textsc{Stage-Text} by $+5.17$ pp across all 2,400 matched starts ($[+3.25, +7.08]$, 17/2/5 tasks; $+7.71$ pp $[+5.21, +10.21]$ on 1,440 strict same-device starts) to reach 39.29\% (63.96\% CSR). Supervising the identical 984-slot 16-query graph with static-image $t{+}10$ SigLIP targets (\textsc{Foresight-SigLIP}, 34.96\%) yields only $+0.83$ pp ($[-1.04, +2.62]$) over \textsc{Stage-Text}, isolating a $+4.33$ pp ($[+2.46, +6.17]$) gain to spatiotemporal V-JEPA~2-AC dynamics foresight. Overall, \textsc{Foresight-JEPA} retains \textbf{93.9\%} of the calibrated oracle ceiling (\textsc{RGB-L2}, 41.83\%), matches stage completion within noise ($-0.93$ pp $[-2.23, +0.43]$), and \emph{exceeds} static-endpoint \textsc{RGB-L2} on motion-rich pouring and transfer tasks while delineating static spatial-memory tasks.
  \item \textbf{Compiled zero-goal execution eliminates runtime overhead and stage-change spikes.} On a single uncontended GPU, \textsc{Foresight-JEPA} runs at 54.44\,ms (18.37\,Hz), matching \textsc{Stage-Text} (54.71\,ms) with zero query overhead, running 10.9\% faster per replan than \textsc{RGB-L2} (61.13\,ms), and eliminating \textsc{RGB-L2}'s 73.57\,ms online stage-change SigLIP+L2 spike.
  \item \textbf{Divisive gain calibration exposes a cross-modal scale confound and rules out autoencoding shortcuts.} Almost the entire $+10.62$\,pp gap between visible-goal reconstruction (\textsc{Full}) and raw \textsc{RGB} stems from a $\approx 190\times$ token-norm mismatch ($197.92$ vs.\ $1.06$): per-token $\ell_2$ divisive normalization alone~\cite{carandini2012normalization} (\textsc{RGB-L2}) captures $+9.58$ pp ($[+7.71, +11.46]$, winning 16/24 tasks), while $4\times$ compression (\textsc{Pooled}, $+0.21$ pp) and visible-goal autoencoding (\textsc{Full}, $+1.04$ pp $[-0.96, +2.96]$, losing on 12/24 tasks) yield no reliable terminal gain---establishing \textsc{RGB-L2} (41.83\%) as the clean oracle ceiling.
\end{itemize}

\section{Related Work}
\paragraph{External visual subgoals vs.\ internalized motor foresight}
Conditioning visuomotor policies on target images or latent visual goals spans latent goal spaces in RIG~\cite{nair2018rig}, VQ-GAN goal tokenization in RoboCat~\cite{bousmalis2023robocat}, multi-modal goal conditioning in Octo~\cite{octo2024}, and language-aligned goal representations in GRIF~\cite{myers2023grif}. Recent systems such as SuSIE~\cite{black2023susie} and coaching modes of $\pi_{0.7}$~\cite{physicalintelligence2026pi07} synthesize scene-adapted visual subgoals online via diffusion models. By contrast, cerebellar-cortical forward model theory argues that skilled motor execution internalizes short-horizon action consequences during learning rather than consulting external sensory templates online~\cite{wolpert1998internal}. We test how much of the visual-subgoal ceiling can be compiled into a goal-free policy during training, calibrated against an unconfounded oracle suite (\textsc{RGB}, \textsc{RGB-L2}, \textsc{Pooled}, \textsc{Full}) sharing identical demonstration endpoints.

\paragraph{Brain-inspired predictive coding and JEPA world models}
Hierarchical predictive coding and active inference posit that neural circuits continually predict upcoming abstract causes rather than reconstructing raw sensory pixels~\cite{rao1999predictive,friston2010free,stachenfeld2017hippocampus}. I-JEPA~\cite{assran2023ijepa} and V-JEPA~2~\cite{assran2025vjepa2} instantiate non-generative latent prediction for vision and video, inspiring robotic adaptations including VLA-JEPA~\cite{sun2026vlajepa} and StageWAM~\cite{liu2026stagewam}. Our controlled dissection sharpens this paradigm along three brain-inspired axes: (i) contrasting action-conditioned spatiotemporal targets (\textsc{Foresight-JEPA}, V-JEPA~2-AC) against static image targets (\textsc{Foresight-SigLIP}) parallels the dorsal action versus ventral perception dissociation~\cite{goodale1992separate}; (ii) contrasting strictly causal future prediction (\textsc{Foresight-JEPA}, no goal in prefix) against visible-goal autoencoding (\textsc{Full}, where queries attend directly to prefix goal tokens $Z$) isolates genuine prospective coding from trivial sensory copying; and (iii) isolating per-token $\ell_2$ normalization (\textsc{RGB-L2}) parallels canonical cortical divisive gain control~\cite{carandini2012normalization}.

\paragraph{Statistical rigor in closed-loop policy evaluation}
Following Agarwal et~al.~\cite{agarwal2021uncertainty}, reset-level confidence intervals on a single training checkpoint cannot quantify training-seed variance, and hardware or serving differences can induce measurable rollout drift. We therefore report paired reset bootstrap intervals, task-level win/tie/loss counts, strict same-device strata, same-checkpoint rerun drift, and explicit single-seed and reset-overlap disclosures.

\section{Method: Brain-Inspired Goal-Free Foresight and Calibrated Oracle Controls}
\label{sec:method}
All evaluated policies adapt the same pretrained $\pi_{0.5}$ PaliGemma + flow-matching action expert~\cite{physicalintelligence2025pi05,beyer2024paligemma,black2024pi0,lipman2023flow}. At each 10-step replan, every policy receives current full-resolution main and wrist RGB observations ($224\times 224$, encoded by the policy vision tower into $V$), the global task prompt, and the active stage instruction ($T$, supplied by the benchmark evaluator). The action expert predicts a 10-step continuous action chunk $a\in\mathbb{R}^{10\times 7}$ (padded to 32 dims) via flow-matching loss $\mathcal{L}_{\rm flow}$ over $u=0.001+0.999r$, $r\sim\mathrm{Beta}(1.5,1)$, with flow time modulating the action expert through AdaRMS. Every 24-task policy trains on the identical dataset (2,400 demonstrations, 2,062,275 action windows), seed 42, batch size 128, and 30,000 optimizer updates, evaluated with EMA weights (decay $0.999$).

\subsection{Top-Down Stage Framing and Internalized Foresight}
To dissect goal-free sensorimotor control without any inference-time goal image, we construct a four-rung ladder whose context prefix contains \emph{zero goal tokens} at both training and execution (Fig.~\ref{fig:arch}a--b):
\begin{itemize}
  \item \textbf{Vanilla $\pi_{0.5}$ (\textsc{Pure}, global instruction only, 968 slots)}: Unmodified $\pi_{0.5}$ reference policy (51 leaves, without discrete state inputs, $\mathcal{L}_{\rm flow}$ alone) conditioned solely on the global task prompt without active stage context.
  \item \textbf{\textsc{Stage-Text} (top-down stage task-set framing, 968 slots)}: Identical 51-leaf $\pi_{0.5}$ backbone and $\mathcal{L}_{\rm flow}$ objective (zero added parameters), resolving cross-stage perceptual aliasing~\cite{miller2001integrative,wilson2014orbitofrontal} via deterministic dual SentencePiece encoding: the active stage label is formatted as \texttt{Subtask:} \emph{stage}\texttt{;} without a duplicate BOS token and prepended directly before the cleaned native global task instruction (asserting a unique BOS token and zero truncation within 200 tokens, ordered as visual tokens, stage text, and task text; Appendix~\ref{app:training}). This structured top-down framing is inherited unchanged by \textsc{Foresight-SigLIP}, \textsc{Foresight-JEPA}, and all oracle-goal controls.
  \item \textbf{\textsc{Foresight-SigLIP} (ventral static-appearance predictive control, 984 slots)}: Appends 16 learnable prospective queries $F\in\mathbb{R}^{16\times 2048}$ after $B=[V,T]$ under block-causal mask $B\to F\to A$ and supervises $H_F$ during training to predict $2\times 2$ pooled, $\ell_2$-normalized $t{+}10$ frozen SigLIP static image latents ($2\times 64\times 2{,}048$) via the same 38-leaf decoder and stop-gradient cosine objective ($\lambda=0.1$), stripping both decoder and teacher at rollout to yield the identical 52-leaf inference graph as \textsc{Foresight-JEPA}.
  \item \textbf{\textsc{Foresight-JEPA} (dorsal spatiotemporal predictive foresight, 984 slots)}: Shares the exact 984-slot $B\to F\to A$ goal-free inference graph (with queries $F$ attending causally to prefix $B$ and bidirectionally among themselves), supervising $H_F$ during training to forecast offline $t{+}10$ frozen V-JEPA~2-AC video-action latents. Within the PaliGemma backbone, $F$ acts as a strictly causal prospective buffer attending only to live vision and structured stage+task text $[V,T]$ and to itself---preventing target leakage while anticipating upcoming sensorimotor state transitions---and the flow-matching action expert reads $[B,F,A]$ to generate continuous action chunks.
\end{itemize}

\begin{table*}[t]
\centering
\footnotesize
\setlength{\tabcolsep}{2.5pt}
\caption{Unified paired closed-loop evaluation across 24 RoboMemArena tasks (training seed 42, matched reset seeds 100--199 and common per-request action noise stream). Latency is median steady-state time per 10-step action chunk on a single uncontended GPU (50 iterations after 5 warmups).}
\label{tab:main}
\begin{tabular}{@{}llcccccrr@{}}
\toprule
Control regime & Policy & Goal at eval? & Prefix & Eval $N$ & Succ. & Terminal (\%) & Stages (\%) & Latency (ms / Hz)\\
\midrule
Global-only ref. & \textsc{Pure} (global prompt only) & No & 968 & 480$^\ddagger$ & 90 & 18.75 & 31.87 & 54.61 / 18.31\\
\midrule
Top-down stage text & \textsc{Stage-Text} (stage prompt, 0 params) & No & 968 & 2,400 & 819 & 34.12 & 60.38 & 54.71 / 18.28\\
Static foresight ctrl. & \textsc{Foresight-SigLIP} ($t{+}10$ SigLIP) & No & 984 & 2,400 & 839 & 34.96 & 59.84 & 54.55 / 18.33\\
Dynamics foresight & \textsc{Foresight-JEPA} ($t{+}10$ V-JEPA~2-AC) & \textbf{No} & \textbf{984} & 2,400 & 943 & \textbf{39.29} & \textbf{63.96} & \textbf{54.44 / 18.37}\\
\midrule
Oracle (uncalibrated) & \textsc{RGB} (raw 512, norm 197.9) & Yes (online) & 1,480 & 2,400 & 774 & 32.25 & 57.33 & ---\\
Oracle (gain-norm.) & \textsc{RGB-L2} (norm 512, norm 1.06) & Yes (online) & 1,480 & 2,400 & 1,004 & 41.83 & 64.88 & 61.13 (+73.57$^\dagger$) / 16.36\\
Oracle (pooled) & \textsc{Pooled} (norm 128, $4\times$) & Yes (table) & 1,096 & 2,400 & 1,009 & 42.04 & 65.56 & 57.46 / 17.40\\
Oracle (autoenc.) & \textsc{Full} (norm 128 + 16Q recon.) & Yes (table) & 1,112 & 2,400 & 1,029 & 42.88 & 66.48 & 57.43 / 17.41\\
\bottomrule
\end{tabular}
\vspace{2pt}
\begin{flushleft}
\footnotesize
$^\ddagger$Vanilla $\pi_{0.5}$ (\textsc{Pure}, 26-task checkpoint at step 30,000, global prompt only) re-evaluated on the matched 480-case same-device subset (historical non-paired 24-task baseline: 19.25\% TSR / 32.25\% CSR); paired subset gains are $+13.54$\ $[+10.00, +17.08]$\,pp (\textsc{Stage-Text}$-$\textsc{Pure}) and $+21.46$\ $[+17.50, +25.42]$\,pp (\textsc{Foresight-JEPA}$-$\textsc{Pure}). $^\dagger$\textsc{RGB-L2} incurs an additional 73.57\,ms median online SigLIP + $\ell_2$ encoding spike at every stage change.
\end{flushleft}
\end{table*}

\paragraph{Training-only predictive coding supervision}
During training only (Fig.~\ref{fig:arch}b), an offline side channel supplies frozen V-JEPA~2-AC ViT-g/16~\cite{assran2025vjepa2} patch latents of the future dual-camera observation at step $t{+}10$---aligned with one 10-step action chunk ($2\times 64\times 1{,}408$ across both $8\times 8$ views, $1{,}998{,}575$ valid windows, symmetric per-token int8 storage). A 2-layer transformer decoder (38 parameter leaves, width 1,024, taking the 16 query states $H_F$ plus 48 learnable mask tokens per view and view embeddings) predicts both views' $8\times 8$ future V-JEPA~2 grids under a stop-gradient cosine prediction-error objective ($\lambda=0.1$):
\begin{equation}
  \mathcal{L} = \mathcal{L}_{\rm flow} + \lambda\,\frac{1}{M|\mathcal{V}|}\sum_{i\in\mathcal{V}}\sum_{j=1}^{M}\bigl[1-\cos(\hat z_{ij},\operatorname{sg}(z_{ij}))\bigr],
  \label{eq:jepa_loss}
\end{equation}
where $M=128$ tokens ($2\times 64$) for \textsc{Foresight-JEPA}.

\paragraph{Compiled zero-goal deployment}
Once predictive supervision has shaped the backbone and prospective queries during learning, both the 38-leaf decoder and target encoder are discarded completely at deployment---analogous to procedural motor consolidation compiling forward expectations directly into fast sensorimotor readout~\cite{wolpert1998internal}. Only 52 parameter leaves are deployed (51 base $\pi_{0.5}$ leaves plus one 32,768-parameter query leaf, zero goal-adapter leaves). At inference, the policy mounts no goal store, executes purely from live $[V,T]$ and learned $F$, and verifies on every action request that no goal-reference tensors or keys are supplied.

\subsection{Calibrated Oracle-Goal Controls and Divisive Gain Normalization}
To establish an exact, unconfounded upper bound for explicit visual subgoal conditioning, we compare four oracle-goal policies that receive the same two-view demonstration stage endpoint at inference. During training, each window pairs with the last pre-action frame pair of its active stage segment (7,000 endpoints); at rollout, the evaluator retrieves a fixed canonical donor endpoint per (\texttt{task}, \texttt{stage}) key (70 entries from 24 training demonstrations). Both $224\times 224$ goal frames are encoded by the frozen SigLIP vision tower~\cite{zhai2023siglip} of initial $\pi_{0.5}$ into $512\times 2{,}048$ patch tokens and injected into prefix $B=[V,Z,T]$ via a learned affine adapter $s\,z_j + e_{\mathrm{goal}}$ ($s=1, e_{\mathrm{goal}}=0$ at init):
\begin{itemize}
  \item \textbf{\textsc{RGB}} (uncalibrated raw 512 tokens, 1,480 slots): Injects all 512 raw frozen SigLIP tokens directly (median raw $\ell_2$ norm $187.76$, range $130.38$--$234.84$), trained with $\mathcal{L}_{\rm flow}$ alone.
  \item \textbf{\textsc{RGB-L2}} (divisive-normalized 512 tokens, 1,480 slots): Applies exact per-token $\ell_2$ divisive gain normalization~\cite{carandini2012normalization} independently across the 2,048 channels in float32 before float16 storage,
  \begin{equation}
    z_j = \frac{x_j}{\|x_j\|_2}, \quad x_j \in \mathbb{R}^{2048},
    \label{eq:l2norm}
  \end{equation}
  matching external goal-token scale to the backbone's native token manifold while keeping all 512 tokens unpooled and $\mathcal{L}_{\rm flow}$ alone. Online deployment encoding matches the cached normalized bank bitwise across all 73,400,320 coordinates.
  \item \textbf{\textsc{Pooled}} ($4\times$ compressed + normalized, 1,096 slots): Averages each nonoverlapping $2\times 2$ patch block ($16\times 16\to 8\times 8$, 128 tokens), applies Eq.~\eqref{eq:l2norm}, and trains with $\mathcal{L}_{\rm flow}$ alone (same 3.353B parameter count as \textsc{RGB} and \textsc{RGB-L2}).
  \item \textbf{\textsc{Full}} (compressed + normalized + visible-goal autoencoding, 1,112 slots): Appends 16 queries $Q$ after $B=[V,Z,T]$ ($B\to Q\to A$) and reconstructs the 128 target tokens $Z$ via Eq.~\eqref{eq:jepa_loss} ($\lambda=0.1$). \emph{Crucially, unlike \textsc{Foresight-JEPA}, $Q$ attends directly to $Z$ inside prefix $B$ during training---turning Eq.~\eqref{eq:jepa_loss} into visible-goal autoencoding rather than temporal prediction---and all 128 goal tokens $Z$ remain required in $B$ at execution.}
\end{itemize}

\section{Experiments and Results}
\subsection{Unified Paired Evaluation Protocol}
We evaluate all policies on the 24 verified RoboMemArena tasks (IDs 1--3 and 6--26; tasks 4 and 5 require separate stage-mapping validation) across 100 resets per task (reset seeds 100--199, 2,400 cases). Every case uses identical verified pre- and post-settling simulator states, exact initial dual-camera pixel checks, 10-step replanning up to 2,500 steps, and the same deterministic per-request Gaussian action-noise stream (seed 42) verified on every request. All results in Tables~\ref{tab:main} and~\ref{tab:contrasts} run under a unified single-node paired protocol with zero dropped episodes (2,400/2,400 for \textsc{Stage-Text}, \textsc{Foresight-SigLIP}, \textsc{Foresight-JEPA}, and all four oracle-goal controls, plus 480/480 on the matched subset for \textsc{Pure}; Appendix~\ref{app:verification}).

We report \emph{Terminal success (TSR)}, the fraction of rollouts satisfying the final task predicate, and \emph{Stage completion (CSR)}, the mean fraction of scored stages completed per rollout. Two-sided 95\% confidence intervals use 10,000 within-task paired bootstrap resamples (seed 42). All four oracle-goal controls are 100\% co-located on the exact same physical device per case; for the goal-free suite, a matched 480-case subset (20 resets/task) is 100\% co-located on the exact same device across all goal-free and oracle policies, while the remaining 1,920 rollouts were scheduled across parallel GPU workers on the same node. Accordingly, Table~\ref{tab:contrasts} reports both full 2,400 contrasts and strict same-device strata (1,440/2,400 for \textsc{Foresight-JEPA} vs.\ \textsc{Stage-Text}; 1,679/2,400 for \textsc{Foresight-JEPA} vs.\ \textsc{RGB-L2}).

\begin{table*}[t]
\centering
\footnotesize
\setlength{\tabcolsep}{1.4pt}
\caption{Key paired contrasts across the 24 RoboMemArena tasks (percentage points, 95\% within-task paired reset bootstrap intervals, and 24-task Win/Tie/Loss counts). Top: internalized spatiotemporal foresight (\textsc{Foresight-JEPA}) vs.\ goal-free and oracle controls. Bottom: single-variable oracle gain-normalization and autoencoding audit.}
\label{tab:contrasts}
\begin{tabular}{@{}llcccc@{}}
\toprule
Contrast & Comparison / isolated mechanism & Paired $N$ & Terminal (pp, 95\% CI) & Stages (pp, 95\% CI) & W/T/L\\
\midrule
\multicolumn{6}{@{}l}{\emph{Internalized spatiotemporal foresight (Foresight-JEPA, zero goal image at inference) vs.\ controls}}\\
\textsc{Fore-JEPA} $-$ \textsc{Stage-Text} (all) & 16Q $t{+}10$ V-JEPA~2 foresight (all) & 2,400 & $+5.17$\ $[+3.25, +7.08]$ & $+3.58$\ $[+2.24, +4.90]$ & 17/2/5\\
\textsc{Fore-JEPA} $-$ \textsc{Stage-Text} (same dev.) & 16Q $t{+}10$ V-JEPA~2 foresight (same device) & 1,440 & $+7.71$\ $[+5.21, +10.21]$ & $+4.80$\ $[+3.08, +6.50]$ & 18/2/4\\
\textsc{Fore-JEPA} $-$ \textsc{Fore-Sig} (all) & Dorsal V-JEPA~2-AC vs.\ static SigLIP (16Q) & 2,400 & $+4.33$\ $[+2.46, +6.17]$ & $+4.11$\ $[+2.75, +5.43]$ & 14/2/8\\
\textsc{Fore-Sig} $-$ \textsc{Stage-Text} (all) & Static $t{+}10$ SigLIP foresight (no goal) & 2,400 & $+0.83$\ $[-1.04, +2.62]$ & $-0.53$\ $[-1.91, +0.81]$ & 10/6/8\\
\textsc{Fore-JEPA} $-$ \textsc{RGB} (all) & Goal-free foresight vs.\ uncalibrated RGB & 2,400 & $+7.04$\ $[+5.17, +8.92]$ & $+6.63$\ $[+5.27, +7.98]$ & 17/2/5\\
\textsc{Fore-JEPA} $-$ \textsc{RGB-L2} (all) & Goal-free foresight vs.\ calibrated oracle (all) & 2,400 & $-2.54$\ $[-4.54, -0.58]$ & $-0.93$\ $[-2.23, +0.43]$ & 10/3/11\\
\textsc{Fore-JEPA} $-$ \textsc{RGB-L2} (same dev.) & Goal-free foresight vs.\ oracle (same device) & 1,679 & $-2.15$\ $[-4.59, +0.28]$ & $-0.54$\ $[-2.11, +1.05]$ & 8/3/13\\
\textsc{Fore-JEPA} $-$ \textsc{Full} (all) & Goal-free foresight vs.\ visible-goal autoenc. & 2,400 & $-3.58$\ $[-5.58, -1.58]$ & $-2.52$\ $[-3.86, -1.19]$ & 9/2/13\\
\midrule
\multicolumn{6}{@{}l}{\emph{Calibrating the oracle-goal ceiling (100\% same physical device; all require goal at inference)}}\\
\textsc{RGB-L2} $-$ \textsc{RGB} & Per-token $\ell_2$ divisive gain norm (512 tok.) & 2,400 & $+9.58$\ $[+7.71, +11.46]$ & $+7.55$\ $[+6.22, +8.91]$ & 16/1/7\\
\textsc{Pooled} $-$ \textsc{RGB-L2} & $4\times$ spatial pooling ($512\to 128$) & 2,400 & $+0.21$\ $[-1.83, +2.25]$ & $+0.68$\ $[-0.71, +2.07]$ & 11/3/10\\
\textsc{Full} $-$ \textsc{RGB-L2} & Pooling + visible-goal 16Q autoencoding & 2,400 & $+1.04$\ $[-0.96, +2.96]$ & $+1.59$\ $[+0.30, +2.89]$ & 9/3/12\\
\bottomrule
\end{tabular}
\end{table*}

\subsection{From Top-Down Stage Framing to Internalized Spatiotemporal Foresight}
Across the 24 RoboMemArena tasks, goal-free sensorimotor competence emerges through two complementary mechanisms (Table~\ref{tab:main}). First, vanilla $\pi_{0.5}$ conditioned only on global task instructions (\textsc{Pure}) achieves 18.75\% terminal success (31.87\% CSR) on the matched 480-case same-device subset (19.25\% TSR / 32.25\% CSR in the historical 2,400-start baseline), failing completely (0\%) on 10 multi-stage drawer, pouring, and microwave tasks where visually similar states recur across phases. Supplying top-down stage framing via zero-parameter dual SentencePiece structuring (\textsc{Stage-Text}) lifts language-only performance by $+13.54$\ $[+10.00, +17.08]$\,pp on the matched 480-case subset and reaches 34.12\% TSR (60.38\% CSR) across all 2,400 starts (outperforming a more complex gated routing + auxiliary-loss variant \textsc{Gate-Aux} at 28.83\% in historical evaluation, Appendix~\ref{app:latency}). Even with clean stage framing, however, symbolic stage text lacks physical forward expectations and trails the calibrated oracle-goal policy \textsc{RGB-L2} by $-7.71$\ $[-9.67, -5.75]$\,pp across all 2,400 starts ($-8.75$\ $[-12.92, -4.79]$\,pp on the 480-case subset, 32.29\% vs.\ 41.04\%).

\begin{figure*}[t]
\centering
\includegraphics[width=0.88\linewidth]{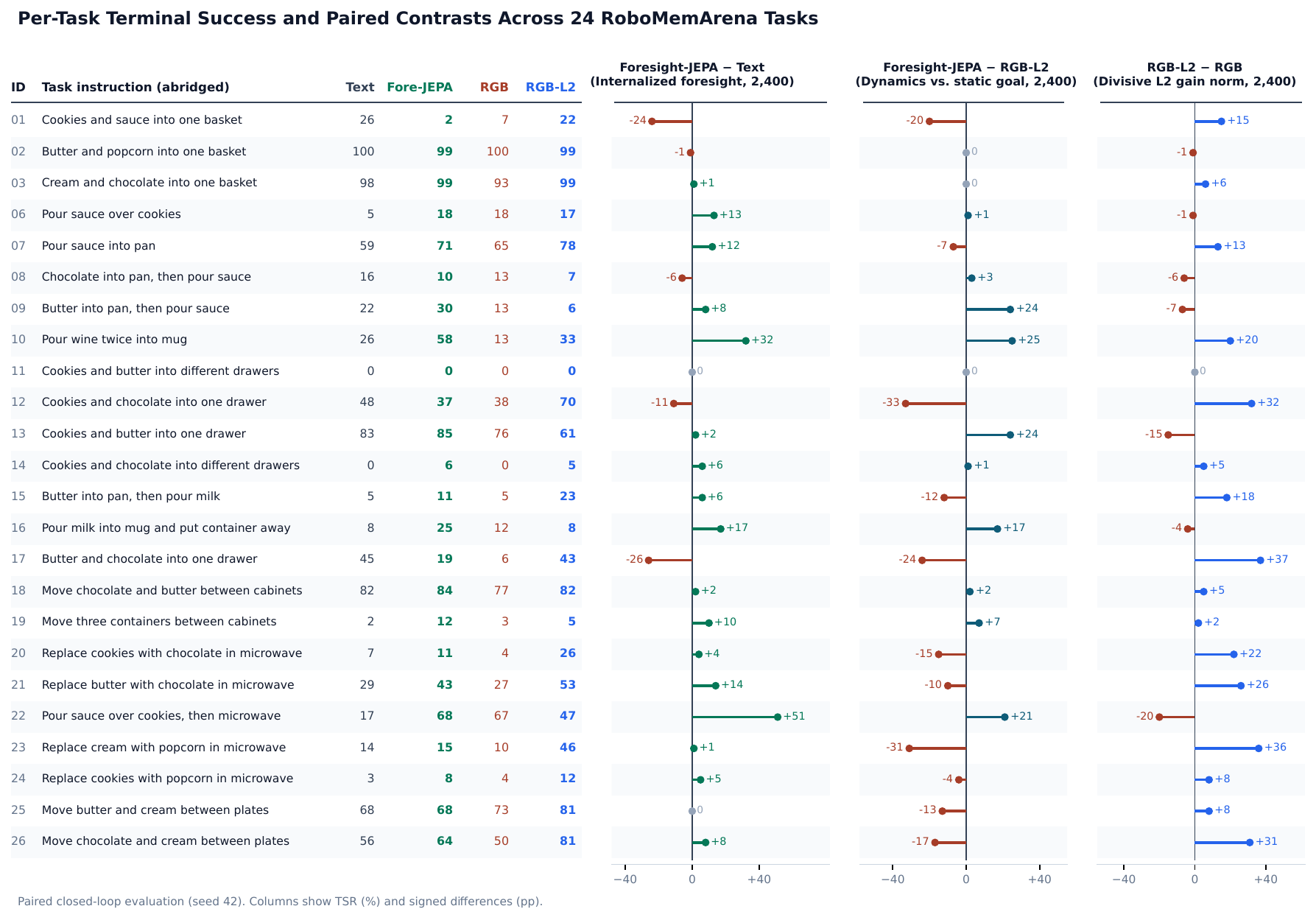}
\caption{Per-task terminal success across all 24 RoboMemArena tasks and three paired contrasts (2,400 starts): (left) internalized spatiotemporal foresight gain (\textsc{Foresight-JEPA} $-$ \textsc{Stage-Text}), (middle) functional dissociation between internalized dynamics foresight and static-endpoint oracle (\textsc{Foresight-JEPA} $-$ \textsc{RGB-L2}), and (right) cross-modal divisive gain calibration (\textsc{RGB-L2} $-$ \textsc{RGB}).}
\label{fig:tasks}
\end{figure*}

Internalizing $t{+}10$ spatiotemporal transitions via our 16 block-causal prospective queries closes nearly all of this remaining sensorimotor gap \emph{without any goal image or lookup table at execution} (Tables~\ref{tab:main}--\ref{tab:contrasts}, Fig.~\ref{fig:arch}c):
\begin{itemize}
  \item \textbf{Substantial closed-loop gain from internalized foresight.} Across all 2,400 starts, \textsc{Foresight-JEPA} reaches \textbf{39.29\%} (943/2,400, 63.96\% CSR), outperforming \textsc{Stage-Text} by $+5.17$\ $[+3.25, +7.08]$\,pp TSR (17/2/5 tasks) and $+3.58$\ $[+2.24, +4.90]$\,pp CSR. Strict hardware-co-located panels confirm even larger within-device gains: $+7.71$\ $[+5.21, +10.21]$\,pp TSR on the 1,440 strict same-device starts (18/2/4 tasks; 24-task bootstrap $[+1.25, +14.79]$\,pp) and $+7.92$\ $[+3.54, +12.29]$\,pp TSR on the matched 480-case subset (32.29\% $\to$ \textbf{40.21\%}, $+21.46$\ $[+17.50, +25.42]$\,pp over \textsc{Pure}).
  \item \textbf{Dorsal spatiotemporal dynamics vs.\ ventral static appearance (\textsc{Foresight-SigLIP}).} Why does predictive supervision help? Supervising the exact same 984-slot 16-query architecture with $t{+}10$ frozen static-image SigLIP latents reaches only 34.96\% TSR (59.84\% CSR), statistically indistinguishable from \textsc{Stage-Text} ($+0.83$\ $[-1.04, +2.62]$\,pp TSR; $-0.53$\ $[-1.91, +0.81]$\,pp CSR). Switching the predictive teacher alone to action-conditioned video latents (V-JEPA~2-AC) in \textsc{Foresight-JEPA} boosts TSR by $+4.33$\ $[+2.46, +6.17]$\,pp ($+4.11$\ $[+2.75, +5.43]$\,pp CSR; 14/2/8 tasks; $+5.75$\ $[+3.17, +8.33]$\,pp on 1,200 same-device starts). Paralleling the dorsal-action versus ventral-perception dissociation~\cite{goodale1992separate}, visuomotor control specifically requires forecasting \emph{spatiotemporal state transitions} rather than static scene semantics.
  \item \textbf{Approaching the calibrated oracle-goal ceiling.} Relative to gain-normalized oracle \textsc{RGB-L2} (41.83\%), goal-free \textsc{Foresight-JEPA} retains \textbf{93.9\%} of terminal success ($-2.54$\ $[-4.54, -0.58]$\,pp across all 2,400 starts; $-2.15$\ $[-4.59, +0.28]$\,pp on the 1,679 strict same-device cases, whose 95\% interval crosses zero) and matches stage completion within statistical noise ($-0.93$\ $[-2.23, +0.43]$\,pp). Notably, \textsc{Foresight-JEPA} beats unnormalized oracle \textsc{RGB} by $+7.04$\ $[+5.17, +8.92]$\,pp despite never seeing a goal image at test time.
  \item \textbf{Cognitive dissociation between motion dynamics and spatial-instance memory (Fig.~\ref{fig:tasks}).} Across all 2,400 starts, \textsc{Foresight-JEPA} improves over \textsc{Stage-Text} across diverse skills ($+51$\,pp on task~22 microwave pour, $+32$\,pp on task~10 wine pouring, $+17$\,pp on task~16 milk mug transfer, $+12$\,pp on task~7 sauce pan). Crucially, comparing \textsc{Foresight-JEPA} against static-endpoint oracle \textsc{RGB-L2} reveals a sharp functional split: internalized $t{+}10$ dynamics foresight \emph{surpasses} static goal snapshots by $+21$ to $+25$\,pp on motion-rich pouring and multi-stage transfer tasks (tasks~9, 10, 13, 22), where intermediate fluid and contact trajectories matter more than a static terminal frame, whereas it trails by $-24$ to $-33$\,pp on fine drawer/container disambiguation tasks (tasks~12, 17, 23) that require instance-specific spatial layout memory~\cite{mcclelland1995there}.
\end{itemize}

\begin{figure*}[t]
\centering
\includegraphics[width=0.92\linewidth]{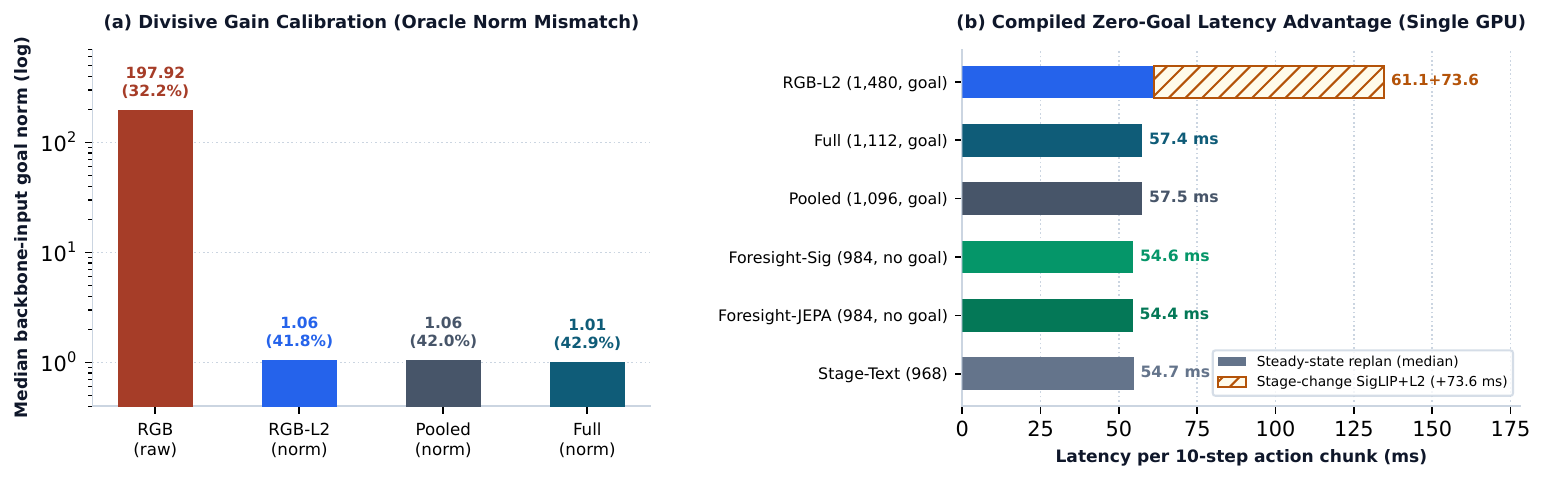}
\caption{\textbf{(a)} Cross-modal divisive gain calibration: median backbone-input goal-token $\ell_2$ norm (log scale) and 2,400-start TSR show that a $\approx 190\times$ scale mismatch causes raw \textsc{RGB} to collapse below goal-free \textsc{Stage-Text}, while unit-normalized \textsc{RGB-L2}, \textsc{Pooled}, and \textsc{Full} restore homeostatic scale ($\approx 1.06$) and cluster near 42\%. \textbf{(b)} Compiled deployment latency on a single uncontended GPU (50 iterations): goal-free \textsc{Foresight-JEPA} runs at 54.44\,ms (18.37\,Hz) with zero query overhead and eliminates the 73.57\,ms stage-change SigLIP+L2 encoding spike of \textsc{RGB-L2}.}
\label{fig:scale}
\end{figure*}

\subsection{Compiled Zero-Goal Latency and System Efficiency}
Table~\ref{tab:main} and Fig.~\ref{fig:scale}b compare single-GPU uncontended steady-state inference latency across the six stage-conditioned architectures (plus \textsc{Pure} at 54.61\,ms / 18.31\,Hz; Table~\ref{tab:latency}). Compiling away external goal tokens shrinks the PaliGemma prefix from 1,480 (\textsc{RGB-L2}) and 1,112 (\textsc{Full}) to 984 (\textsc{Foresight-JEPA} and \textsc{Foresight-SigLIP}). Appending the 16 prospective queries to \textsc{Stage-Text} adds virtually zero steady-state latency (54.44\,ms / 18.37\,Hz vs.\ 54.71\,ms / 18.28\,Hz). Compared to calibrated oracle \textsc{RGB-L2} (61.13\,ms), goal-free \textsc{Foresight-JEPA} runs 10.9\% faster on every 10-step replan and completely eliminates the 73.57\,ms online SigLIP+L2 encoding spike at stage transitions (which spikes single-step oracle latency to $134.7$\,ms).

\subsection{Divisive Gain Calibration vs.\ Compression and Visible-Goal Autoencoding}
Judging internalized foresight honestly requires an unconfounded oracle ceiling. Before introducing the single-variable \textsc{RGB-L2} control, comparing \textsc{Full} (42.88\%) directly against raw \textsc{RGB} (32.25\%) suggested an apparent $+10.62$\,pp gain from spatial compression and visible-goal JEPA reconstruction. Our same-device decomposition overturns that attribution and reveals two neuro-computational lessons (Table~\ref{tab:contrasts}, Fig.~\ref{fig:scale}a, Fig.~\ref{fig:tasks} right):
\begin{itemize}
  \item \textbf{Divisive $\ell_2$ gain normalization explains $+9.58$\,pp of the oracle gap.} Applying Eq.~\eqref{eq:l2norm} alone to the 512 SigLIP tokens raises terminal success from 32.25\% to 41.83\% ($+9.58$\ $[+7.71, +11.46]$\,pp; task-level bootstrap $[+3.50, +15.79]$\,pp; 16 wins, 1 tie, 7 losses). Checkpoint inspection explains why: fine-tuning at learning rate $5\times 10^{-5}$ leaves the scalar adapter $s$ unable to counter raw SigLIP magnitude, resulting in a median backbone-input goal norm of \textbf{197.92} for \textsc{RGB}---nearly $190\times$ larger than \textbf{1.06} (\textsc{RGB-L2}), \textbf{1.06} (\textsc{Pooled}), and \textbf{1.01} (\textsc{Full}). Much as cortical divisive normalization prevents high-amplitude inputs from saturating downstream multimodal integration~\cite{carandini2012normalization}, restoring unit token norm unlocks external goal conditioning.
  \item \textbf{$4\times$ compression preserves accuracy, whereas visible-goal reconstruction collapses to trivial autoencoding.} Relative to \textsc{RGB-L2}, \textsc{Pooled} changes TSR by $+0.21$\ $[-1.83, +2.25]$\,pp (11/3/10 tasks; 691 case disagreements). Adding 16 queries and Eq.~\eqref{eq:jepa_loss} on \emph{already-visible} prefix goals (\textsc{Full}) changes TSR by only $+1.04$\ $[-0.96, +2.96]$\,pp (task-level bootstrap $[-4.54, +6.83]$\,pp, losing on 12/24 tasks, 9/3/12), within cross-device rerun drift ($+1.46$\,pp TSR and $+2.34$\,pp CSR on 480 moved \textsc{Pooled} cases; Appendix~\ref{app:verification}). Offline diagnostics confirm that a stage-mean template already achieves $0.9995$ cosine similarity (Appendix~\ref{app:latency}): when target tokens $Z$ are visible in $B$, reconstruction degenerates into sensory copying rather than predictive dynamics learning.
\end{itemize}
Thus, gain-calibrated \textsc{RGB-L2} (41.83\%)---rather than unnormalized \textsc{RGB} (32.25\%)---establishes the rigorous oracle reference against which goal-free \textsc{Foresight-JEPA} (39.29\%, 93.9\% retention) must be evaluated.

\section{Limitations, Cognitive Scope, and Open Questions}
\paragraph{Functional-isomorphism scope, single training seed, and remaining ablations}
Our brain-inspired analogies operate strictly at the computational and algorithmic levels (top-down stage framing, prospective latent prediction, and divisive gain normalization) rather than biological spiking or circuit-level isomorphism. Empirically, every arm in Table~\ref{tab:main} evaluates a single training checkpoint (seed 42). An earlier 3-seed pilot on revised data (seeds 42, 43, 44; Appendix~\ref{app:latency}) evaluated visible-goal \textsc{Full} minus \textsc{Stage-Text} and exhibited wide seed variance ($+4.58$, $+3.33$, and $-9.58$\,pp), underscoring that multi-seed replication of goal-free \textsc{Foresight-JEPA} is essential before claiming broad seed-invariant gains~\cite{agarwal2021uncertainty}. Moreover, while \textsc{Foresight-SigLIP} isolates the target latent space (V-JEPA~2-AC vs.\ SigLIP at fixed $t{+}10$ and 16 queries), disentangling prediction horizon ($t{+}10$ dynamics vs.\ sparse stage-endpoint semantics) and testing an unregularized 16-query ($\lambda{=}0$) goal-free control remain important follow-up ablations.

\paragraph{Cognitive architecture boundary: episodic spatial memory, metacognitive stage control, and reset overlap}
This study deliberately isolates one pillar of a broader brain-inspired cognitive world model: \emph{fast, internalized short-horizon ($t{+}10$) sensorimotor foresight}. Its two empirical boundaries point directly to complementary cognitive modules. First, whereas internalized foresight surpasses static goal images on dynamic pouring and transfers, fine spatial disambiguation among identical drawers or containers still benefits from explicit visual references (Fig.~\ref{fig:tasks}), motivating integration with hippocampal-like explicit spatiotemporal and episodic memory~\cite{mcclelland1995there,stachenfeld2017hippocampus}. Second, all stage-conditioned policies receive active stage text from the benchmark evaluator in simulation, leaving autonomous prefrontal-like metacognitive progress monitoring, stage-transition detection, and physical-robot deployment to system-level integration. Regarding scene novelty, 2,136 of the 2,400 evaluation task--reset IDs (89.0\%) numerically appear in the source demonstration inventory (Appendix~\ref{app:verification}); on the 264 non-matching IDs (across 9 tasks), \textsc{Foresight-JEPA} still rises to 28.03\% (74/264 vs.\ 21.97\%, 58/264 for \textsc{Stage-Text}) while \textsc{RGB-L2} beats \textsc{RGB} (30.30\% vs.\ 23.11\%).

\paragraph{Operational disclosures}
To accelerate training, \textsc{RGB-L2} increased data-parallel worker count at update 10,000 while keeping global batch size (128), optimizer state, and total updates unchanged (Appendix~\ref{app:training}). The vanilla $\pi_{0.5}$ (\textsc{Pure}) reference checkpoint trained on all 26 RoboMemArena tasks to update 30,000; Table~\ref{tab:main} re-evaluates it on our matched 480-case same-device subset (historical 2,400-start baseline in Table~\ref{tab:earlier}), while keeping Table~\ref{tab:contrasts} focused on 24-task checkpoints; moreover, the \textsc{Pure}$\to$\textsc{Stage-Text} jump combines zero-parameter prompt structuring with evaluator-supplied stage labels. Counterfactual reference-swapping rollouts on fixed oracle checkpoints also remain future work to separate active visual-goal tracking from backbone scale preservation.

\newpage
\section{Conclusion}
Our controlled 2,400-start paired dissection on RoboMemArena demonstrates that internalizing short-horizon spatiotemporal foresight via \emph{goal-free Predictive JEPA} enables stage-conditioned VLA policies to approach explicit visual-subgoal performance without runtime goal pipelines. Pairing zero-parameter top-down stage framing ($B=[V,T]$) with 16 block-causal prospective queries supervised solely during training on $t{+}10$ V-JEPA~2-AC dynamics latents (\textsc{Foresight-JEPA}) yields substantial closed-loop gains over \textsc{Stage-Text} ($+5.17$\,pp overall; $+7.71$\,pp same-device) and static-appearance foresight ($+4.33$\,pp over \textsc{Foresight-SigLIP}), retains 93.9\% of the divisive-normalized oracle ceiling (\textsc{RGB-L2}, 41.83\%) while outperforming static goal snapshots on dynamic pouring and transfer tasks, and executes at 54.44\,ms (18.37\,Hz) without stage-switch encoding spikes. Together with our divisive gain-normalization audit ($+9.58$\,pp over uncalibrated \textsc{RGB}), these results establish internalized predictive coding as an efficient sensorimotor foundation ready to couple with explicit episodic memory and autonomous metacognitive control in full cognitive world models.

\clearpage
\raggedbottom
\bibliographystyle{plainnat}
\bibliography{references}

\clearpage
\appendices
\setcounter{figure}{0}
\renewcommand{\thefigure}{A\arabic{figure}}
\setcounter{table}{0}
\renewcommand{\thetable}{A\arabic{table}}

\section{Training Details, Parameter Trees, and Operational Disclosures}
\label{app:training}
All seven 24-task stage-conditioned policies (\textsc{Stage-Text}, \textsc{Foresight-SigLIP}, \textsc{Foresight-JEPA}, \textsc{RGB}, \textsc{RGB-L2}, \textsc{Pooled}, and \textsc{Full}) share the $\pi_{0.5}$ PaliGemma initialization, AdamW with $(\beta_1,\beta_2)=(0.9,0.95)$, $\epsilon=10^{-8}$, weight decay $10^{-10}$, gradient clipping at 1.0, linear warmup to $5\times 10^{-5}$ over 10,000 updates, batch size 128, 30,000 total updates, seed 42, and EMA evaluation weights (decay 0.999). Training uses 2,400 demonstrations of the 24 tasks (2,062,275 action windows).

\paragraph{Stage prompt structuring}
Vanilla $\pi_{0.5}$ (\textsc{Pure}) encodes only the global task prompt via standard prompt tokenization (without discrete state inputs, 51 leaves, 968 slots, trained on all 26 RoboMemArena tasks to update 30,000). Every stage-conditioned policy (\textsc{Stage-Text}, \textsc{Foresight-JEPA}, \textsc{Foresight-SigLIP}, and all four oracle-goal controls) inherits the identical zero-parameter dual-span prompt structuring: (1) the active stage label is formatted as \texttt{Subtask:} \emph{stage}\texttt{;} and tokenized without a duplicate BOS token; (2) the cleaned global task instruction is tokenized with a leading BOS token; (3) the two spans are concatenated after the visual prefix (visual tokens, stage text, then task text) with runtime assertions verifying exactly one BOS token, zero forbidden metadata keys, and zero truncation within the 200-token context limit.

\paragraph{Exact parameter tree counts}
Base $\pi_{0.5}$ (\textsc{Pure} and \textsc{Stage-Text}) has 51 parameter leaves. Adding the goal scale and role adapter (\textsc{RGB}, \textsc{RGB-L2}, \textsc{Pooled}) yields 53 leaves (3,353,435,921 parameters). \textsc{Full} adds 16 queries and a 38-leaf decoder during training (92 leaves, 3,382,975,249 parameters) and strips the decoder at inference (54 leaves, 3,353,468,689 parameters, retaining the goal adapter and 16 queries). \textsc{Foresight-JEPA} has 90 leaves during training (51 base + 1 query leaf + 38 decoder leaves) and strictly strips the 38-leaf decoder at inference, leaving \textbf{52 leaves} (32,768 extra deployed parameters over \textsc{Stage-Text}, zero goal-adapter leaves). \textsc{Foresight-SigLIP} strips both its 38-leaf decoder and 23-leaf teacher tower from 113 training leaves down to the exact same 52-leaf inference graph.

\paragraph{Operational difference in RGB-L2 training}
All 24-task policies shared the identical global batch size (128), optimizer schedule, and 30,000-update budget. To accelerate training, \textsc{RGB-L2} increased data-parallel worker count after update 10,000 while preserving global batch size, optimizer state, EMA state, and verified deterministic batch ordering. Across all 35,840 evaluated patches, \textsc{RGB-L2} raw normalized norms lie in $[0.99976, 1.00024]$ and backbone-input norms after learned $s=1.0404$ and $\|e_{\mathrm{goal}}\|_2=0.1066$ have median \textbf{1.0581} (range $1.0533$--$1.0638$), matching \textsc{Pooled} ($1.06$) and \textsc{Full} ($1.01$) and contrasting sharply with raw \textsc{RGB} ($197.92$).

\begin{figure}[t]
\centering
\includegraphics[width=\linewidth]{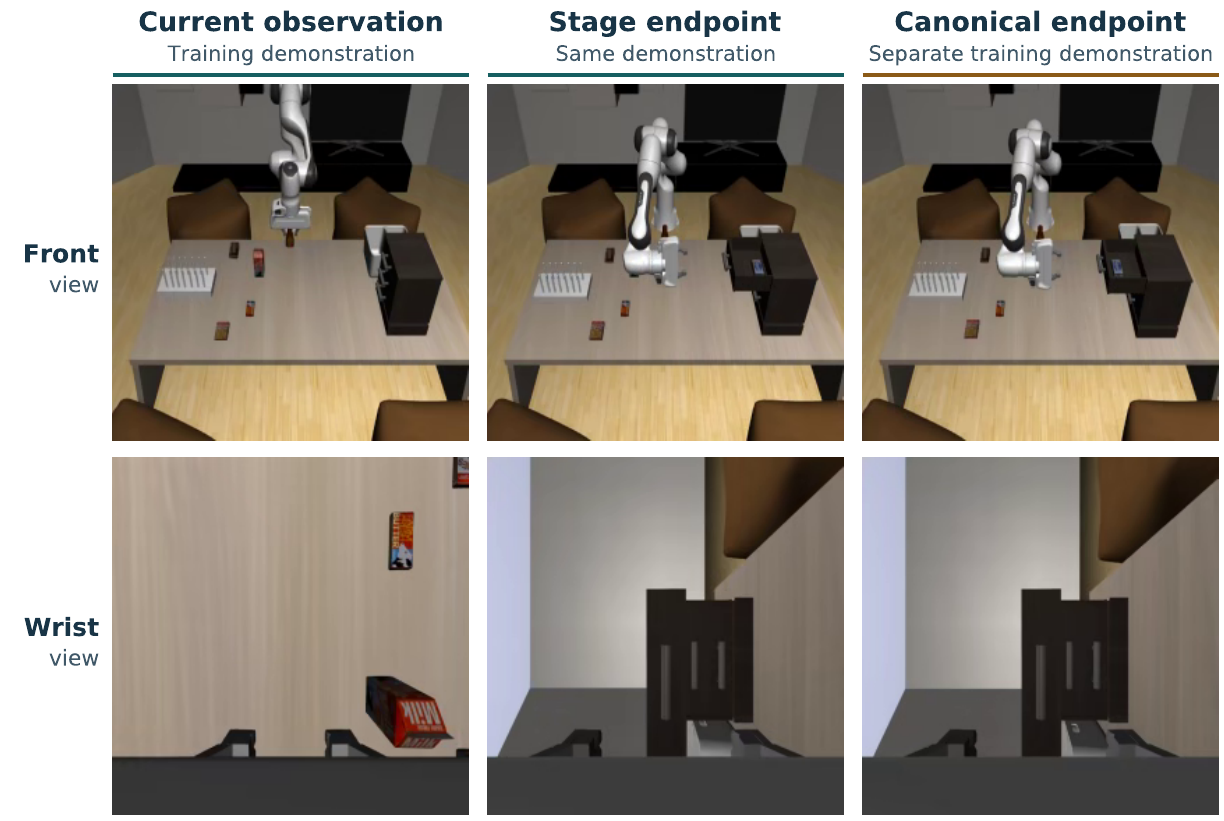}
\caption{Illustration of demonstration-endpoint shift in oracle-goal conditioning (opening the top drawer in RoboMemArena): training pairs the current observation (left) with its own episode endpoint (middle), whereas rollout retrieves a fixed donor demonstration endpoint (right). Goal-free \textsc{Foresight-JEPA} eliminates this reference lookup at execution.}
\label{fig:example}
\end{figure}

\section{Paired Verification, Rerun Drift, and Collection-ID Overlap}
\label{app:verification}
\paragraph{Zero-goal inference verification}
For every action request of \textsc{Pure}, \textsc{Stage-Text}, \textsc{Foresight-SigLIP}, and \textsc{Foresight-JEPA}, the evaluation harness verifies: (i) identical deterministic per-request Gaussian action noise, (ii) exact pixel-level identity of the initial dual-camera observations, (iii) deterministic device binding per rollout worker, and (iv) verified goal-free inference mode with no goal store or goal-reference keys present. All 2,400 \textsc{Foresight-JEPA}, 2,400 \textsc{Stage-Text}, 2,400 \textsc{Foresight-SigLIP}, and 480 matched-subset \textsc{Pure} episodes passed with zero dropped episodes. Across all runs, three isolated microwave rollouts triggered the benchmark's dark-wrist rendering guard on initial execution and completed cleanly upon single-case rerun with verified identical initial pixels and noise stream.

\paragraph{Same-checkpoint rerun drift across devices}
To quantify hardware-instance sensitivity, 480 cases (20 resets/task with $(\mathrm{seed}-100)\bmod 5 = 4$) were re-evaluated on a separate set of GPU workers on the same node for \textsc{RGB}, \textsc{Pooled}, and \textsc{Full} using identical checkpoints, reset seeds, and noise streams. Comparing the rerun outcomes against the original records reveals substantial episode-level sensitivity to hardware/server instance: terminal outcomes flipped on 88/480 (18.3\%) starts for \textsc{Full} ($-0.83$\,pp TSR, $-0.18$\,pp CSR), 61/480 (12.7\%) for \textsc{Pooled} ($+1.46$\,pp TSR, $+2.34$\,pp CSR), and 63/480 (13.1\%) for \textsc{RGB} ($-0.63$\,pp TSR, $-1.03$\,pp CSR). Because $+1.46$\,pp TSR and $+2.34$\,pp CSR exceed the entire \textsc{Full}$-$\textsc{RGB-L2} difference ($+1.04$\,pp TSR, $+1.59$\,pp CSR), small single-seed margins around 1--2\,pp cannot be interpreted as robust architectural gains.

\paragraph{Collection-ID overlap split (264 non-matching vs.\ 2,136 matching)}
Table~\ref{tab:overlap} splits all 2,400 evaluation cases across all seven 2,400-start policies by whether the numerical \texttt{(task\_\allowbreak{}id, reset\_\allowbreak{}id)} appears in the source demonstration collection inventory (264 non-matching IDs unevenly distributed across 9 tasks vs.\ 2,136 matching IDs across 24 tasks). On the 264 non-matching IDs, pooled terminal success rises from 21.97\% (58/264) for \textsc{Stage-Text} to 28.03\% (74/264) for \textsc{Foresight-JEPA} and 33.33\% (88/264) for \textsc{Foresight-SigLIP}, while \textsc{RGB-L2} outperforms raw \textsc{RGB} (30.30\% vs.\ 23.11\%).

\begin{table}[t]
\centering
\footnotesize
\caption{Breakdown by demonstration collection-ID overlap (TSR\% / CSR\%).}
\label{tab:overlap}
\setlength{\tabcolsep}{3.2pt}
\begin{tabular}{@{}lcc@{}}
\toprule
Policy & 264 non-matching IDs & 2,136 matching IDs\\
\midrule
\textsc{Stage-Text} (no goal) & 21.97 / 32.77 & 35.63 / 63.79\\
\textsc{Foresight-Sig} (no goal) & 33.33 / 43.47 & 35.16 / 61.87\\
\textsc{Foresight-JEPA} (\textbf{no goal}) & \textbf{28.03 / 40.43} & \textbf{40.68 / 66.86}\\
\midrule
\textsc{RGB} (raw, goal) & 23.11 / 34.17 & 33.38 / 60.19\\
\textsc{RGB-L2} (norm, goal) & 30.30 / 39.90 & 43.26 / 67.97\\
\textsc{Pooled} (norm 128, goal) & 25.00 / 35.29 & 44.15 / 69.30\\
\textsc{Full} (norm 128+Q, goal) & 34.47 / 48.14 & 43.91 / 68.74\\
\bottomrule
\end{tabular}
\end{table}

\section{Latency Details and Earlier Complementary Ablations}
\label{app:latency}
Table~\ref{tab:latency} reports detailed single-GPU uncontended inference timings across all seven latency-benchmarked architectures. Table~\ref{tab:earlier} reproduces the earlier seed-42 ablation panel (distinct evaluation campaign from the unified paired protocol) documenting fixed-query reconstruction weight ($\lambda=0$ vs.\ $0.1$, $+3.96$\,pp, task-mix interval $[-1.42, +9.33]$\,pp), fixed random goal codes ($33.21\%$), and \textsc{Auxiliary-Only} ($36.79\%$, where goal tokens and 16 queries were both masked from the action expert while training-time visible-goal reconstruction shaped the trunk).

\begin{table}[t]
\centering
\footnotesize
\caption{Single-GPU uncontended steady-state inference latency (50 iterations after 5 warmups, 10-step flow chunks).}
\label{tab:latency}
\setlength{\tabcolsep}{3.5pt}
\begin{tabular}{@{}lrrrr@{}}
\toprule
Policy & Slots & Median (ms) & p95 (ms) & Freq (Hz)\\
\midrule
\textsc{Pure} (global, no goal) & 968 & 54.61 & 55.62 & 18.31\\
\textsc{Stage-Text} (no goal) & 968 & 54.71 & 55.96 & 18.28\\
\textsc{Foresight-JEPA} (no goal) & 984 & 54.44 & 55.60 & 18.37\\
\textsc{Foresight-Sig} (no goal) & 984 & 54.55 & 55.64 & 18.33\\
\textsc{Pooled} (goal table) & 1,096 & 57.46 & 59.13 & 17.40\\
\textsc{Full} (goal table) & 1,112 & 57.43 & 63.33 & 17.41\\
\textsc{RGB-L2} (online goal) & 1,480 & 61.13 & 64.97 & 16.36\\
\quad + stage-change SigLIP+L2 & --- & +73.57 & +74.49 & ---\\
\bottomrule
\end{tabular}
\end{table}

\begin{table}[t]
\centering
\footnotesize
\caption{Historical 24-task baseline progression (top; separate evaluation runs, 2,400 starts/policy) and archived seed-42 ablation panel (bottom, 2,400 starts/policy).}
\label{tab:earlier}
\setlength{\tabcolsep}{3.2pt}
\begin{tabular}{@{}lrrr@{}}
\toprule
Historical / Archived Policy & Succ. & TSR (\%) & CSR (\%)\\
\midrule
Vanilla $\pi_{0.5}$ (\textsc{Pure}, 26-task, historical) & 462 & 19.25 & 32.25\\
\textsc{Subtask-Gate Aux} (historical) & 692 & 28.83 & 55.15\\
\textsc{Foresight-SigLIP} (historical) & 849 & 35.38 & 60.20\\
\midrule
Stage text (archived paired) & 752 & 31.33 & 58.27\\
Fixed random codes & 797 & 33.21 & 59.57\\
Auxiliary only (goal+Q masked) & 883 & 36.79 & 62.52\\
Full architecture, $\lambda=0$ & 927 & 38.63 & 63.32\\
Compact, action loss & 970 & 40.42 & 64.45\\
Full architecture, $\lambda=0.1$ & 1,022 & 42.58 & 65.97\\
\bottomrule
\end{tabular}
\end{table}

\paragraph{Template reconstruction diagnostic and 3-seed pilot}
Across the 7,000 training endpoints split into even/odd episodes, a stage-only average template already achieves mean patchwise cosines of $0.99949$ (front) and $0.99825$ (wrist), nearly matching the trained \textsc{Full} decoder logging averages ($0.9996$ and $0.9989$), confirming that high reconstruction cosine on visible goals does not prove instance-specific recovery. In a separate revised-data 3-seed pilot (1,920 demos, 240 starts/seed), \textsc{Full} minus \textsc{Stage-Text} yielded $+4.58$, $+3.33$, and $-9.58$\,pp across seeds 42, 43, and 44 (mean $-0.56$\,pp), motivating multi-seed validation in future work.

\end{document}